# Diagnosing Outer Step Computation in Tiny Recursive Models

Christopher Banner and Yousef Nijim

Preprint manuscript

## Abstract

Final accuracy and the step at which an answer first appears do not establish how a recurrent model computed it. We train Tiny Recursive Model (TRM) variants to compose four random permutations with all input maps visible, then exchange their carried prediction and latent states between inputs. Evaluation uses a held-out test set that training never touched, with 20 donors per recipient and bootstrap intervals. In a post-normalization, detached-training fit, replacing both states immediately before the first accurate outer step preserved the recipient answer (100.0%, 95% CI 99.9–100.0). In two pre-normalization, full-backpropagation fits whose accurate answers likewise first appeared at step 2, replacing the prediction state at that boundary instead produced the donor answer on 98.8% and 96.9% of swaps. One of these fits received no final-answer or halt loss before step 3. After the answer appeared, every fit we tested behaved alike: the prediction state decided the output, and the latent state could be exchanged freely. The same signature appears in a publicly released TRM trained by others on Sudoku-Extreme, where swapping the prediction state left 0.0% of recipient puzzles solved while swapping the latent state cost almost nothing. Identical answer timing can therefore accompany quite different dependence on the carried state. We do not identify which training difference produces each pattern.

## 1 Introduction

A Tiny Recursive Model (TRM) applies a small shared network repeatedly to refine a prediction and a latent state [1]. The architecture permits an intermediate result to be stored and used on the next iteration. It does not establish that a trained model uses this route. A correct answer can emerge late because the model has accumulated several partial results, because a later step recomputes the answer from the input, or because earlier steps change when the model is ready to produce it. Final accuracy does not distinguish these cases.

Pointer chasing makes this distinction testable. The task specifies an ordered composition, but a model that sees all maps at once need not assign one hop to each outer step. Work on the parallel capabilities of transformers shows why an ordered task is not, by itself, evidence of ordered execution in the model [2]. Recent recursive message-passing work explores how task structure and training affect benchmark performance [3]. Our question is different: when a trained model first answers correctly, does it use the instance-specific content of its earlier outer states?

We address this question by recording when answers become correct and then changing the state passed from one outer step to the next. The intervention separates information that can be decoded from a state from information the model actually relies on, a distinction also made in work on behavioral probing [4]. In the language of causal abstraction, replacing a recipient state with the corresponding donor state is an interchange intervention [5].

In the closest comparison, Sesodia et al. used activation patching to study a looped transformer trained to traverse a single directed cycle with a hop curriculum [6]. Their intervention supports the use of intermediate states in that setting. We instead compose four independent maps, give the model all maps at once, and separately intervene on the prediction and latent states passed between outer steps. The two settings test related questions about state use without imposing the same computational demands.

Pointer chasing gives clean targets, but a model that sees every map can solve it in one pass, so the task does not by itself demand several steps. We therefore repeat the swap test on Sudoku-Extreme [1], a benchmark on which TRM improves over many outer steps, using a checkpoint trained by other authors with the released TRM code [7].

*Code and results: https://github.com/usafhulk/trm-outer-step-swaps*

# 2 Methods

## 2.1 Task and model

Each four-hop example contains four random permutations over 16 positions. For each start position, the target is the endpoint after applying the permutations in order. The main experiments expose all four maps at every outer step. This design tests how the model chooses to compute when it has full information; it does not force the model to distribute one hop per outer step.

The TRM uses a two-layer shared transformer with hidden width 256 and eight attention heads. Each outer step performs four inner updates to the latent state `z`, then updates the prediction state `y` using the same network. The model was run for eight outer supervision steps, indexed from zero. The three-seed configuration used post-normalization, detachment between outer steps during training, and auxiliary supervision on the first three hop targets. The nonrecurrent comparator consumes all maps in one forward pass and produces separate outputs for hop depths 1–4. Its hop heads are not recurrent steps.

## 2.2 Training and evaluation

Training used 100,000 four-hop instances generated with data seed 42. A separate set of 4,000 instances (seed 10,042) was monitored during training. All state interventions and Tables 1–4 use held-out test sets generated with seeds 40,042 (four hops), 50,042 (two hops) and 60,042 (three hops). The training loop never builds these test sets, and none of their instances occurs in the training data. Training-time curves (Figures 2 and 4, the pc-r022 epoch log and the earlier inner-update sweep) and the comparator accuracies come from the validation set. The same datasets served for training seeds 42, 43, and 44. Each run lasted 25 epochs with batches of 64, AdamW with a peak learning rate of 0.0003, weight decay of 0.1, and 1,000 warm-up steps. We evaluated the final checkpoint with its exponential-moving-average weights.

**Position accuracy** is the mean fraction of the 16 start positions whose predicted endpoints are correct, and **exact-instance accuracy** counts an instance as correct only when all 16 endpoints are right. Timing tables use position accuracy; the state interventions use exact-instance accuracy. We call the first outer step with at least 99.9% position accuracy the emergence step. Intervals are 95% percentile bootstraps over instances (2,000 resamples), except where a single proportion over independent instances is reported, which uses a Wilson interval.

## 2.3 State intervention

Interventions ran on CPU with the final exponential-moving-average weights, over the first 1,000 instances of the four-hop test set. Each recipient A was paired with 20 donors B. The first donor is the instance just before A, wrapping around at the start; the other 19 come from distinct random cyclic shifts, so every instance serves as a donor exactly once per shift. We ran the model on both inputs and, just before a chosen outer step, replaced A’s carried prediction state `y`, latent state `z`, or both with B’s, leaving A’s maps and any unswapped state unchanged. We cut before zero-indexed steps 1, 2, and 3 and always ran the full rollout rather than stopping on the predicted halt signal.

For a swap before step s, the hybrid target applies B’s first s maps followed by A’s remaining maps. A hop-by-hop algorithm would produce this answer if the state at the cut held the first s hops. We score every outcome against the complete A, B, and hybrid answers. Exact agreement with the hybrid gives the interchange intervention accuracy of that one candidate alignment on these swaps; it does not measure the faithfulness of a complete causal abstraction [5]. Scores were first averaged over the 20 donors of each recipient, because swaps that share a recipient are not independent, and the intervals then resample recipients. In a separate reset test, we replaced both states with their learned initial values.

## 2.4 Additional controls

We used three sets of previously trained models to test how the result depends on the compute budget and training objective. First, in an earlier pre-normalization configuration with full gradients across outer steps, we trained one model at each of 1, 2, 4, and 8 inner latent updates per outer step. Second, in the post-normalization, detached configuration, we compared three seed-42 runs: no auxiliary loss, a one-hop target at outer step 0, and one-, two-, and three-hop targets at steps 0–2. All three used full visibility and a 25-epoch budget. These are training-time comparisons of separate fits, not inference-time ablations of one checkpoint. Third, we trained a delayed-supervision fit (pc-r022) from the seed-42 pre-normalization, full-backpropagation configuration (pc-r014), not from the post-normalization comparison. Both fits exposed all maps from step 0 and retained auxiliary latent targets at steps 0–2. In pc-r022, prediction cross-entropy and the halt loss were applied only from step 3 onward. Validation also ran every epoch rather than every ten epochs. We therefore treat this as a comparison of two fitted models, not as a replicated, single-variable intervention on the training objective.

### 2.5 A public TRM on Sudoku-Extreme

To see whether the pattern holds beyond our own models, we applied the same procedure to a TRM we did not train. The checkpoint is the MLP variant (5.03M parameters) released by Illouz [7], trained on 1,000 Sudoku-Extreme puzzles with augmentation using the official TRM code [1]. We imported that code unchanged, so the forward pass is the one the model was trained with. In the official implementation the carried pair is (z_H, z_L); the output head reads z_H, which plays the role of `y`, and z_L is the latent `z`. One outer step makes three passes over the latent update and the answer update (six latent updates each), and evaluation always runs the full 16 outer steps.

We drew 1,000 puzzles from the 422,786-puzzle test split with a fixed seed and gave each recipient 5 donors, using the same cyclic-shift scheme. Sudoku has no partial-composition target, so we scored swaps against the recipient’s and donor’s solutions on the recipient’s blank cells, along with whether the recipient’s puzzle was solved exactly. Two independent solutions agree on 11.1% of those cells by chance. Swaps were made before outer steps 1, 2, 4, 8, and 12.

# 3 Results

## 3.1 Final accuracy conceals when the answer appears

All three TRM runs finished at 99.98% four-hop test accuracy or better, yet their emergence steps ranged from 0 to 2. Seed 43 sits on the boundary: it reached 99.88% at step 1 and passed the criterion at step 2, whereas the validation set used during training had put it at step 1. The nonrecurrent comparator reached 100% for seeds 42 and 44 but only 49.314% for seed 43 (validation set). None of the intervention results depend on the comparator runs being equally successful; the swaps test what the trained TRM used.

**Table 1. Emergence and final accuracy by seed.** Four-hop position accuracy on the held-out test set (comparator: validation set).

| Seed | First outer step at ≥99.9% | TRM final position accuracy | Comparator final position accuracy |
| --- | --- | --- | --- |
| 42 | 0 | 100.00% | 100% |
| 43 | 2 (99.88% at step 1) | 99.98% | 49.314% |
| 44 | 2 | 100.00% | 100% |

## 3.2 State swaps separate delayed computation from answer retention

On the 1,000 test recipients, the unperturbed seed-44 run matched A exactly on none of the instances at steps 0 and 1 and on all of them from step 2 onward. Swapping both states before step 2 changed nothing: A’s answer held on 100.0% of swaps (95% CI 99.9–100.0) through the last step, and B’s answer never appeared, not even one step later. Swapping only `y` before step 3 had the opposite effect, producing B’s answer on every swap from step 3 on. Swapping `z` alone before step 3 left A’s answer in place. Resetting both states before step 1 pushed the first exact answer from step 2 to step 3.

| Intervention | Exact match to A | Exact match to B | Exact match to hybrid |
| --- | --- | --- | --- |
| Swap y and z before outer step 2 | 100% | 0% | 0% |
| Swap y before outer step 3 | 0% | 100% | 0% |

**Figure 1. Exact-instance matches before and after a state swap.** The unperturbed run first returns the recipient’s answer at step 2. Substituting both donor states just before that step leaves the answer unchanged; substituting only the donor prediction state before step 3 switches the output to the donor’s answer. A dash marks a step before the perturbed rollout began. All conditions use n = 1,000 held-out recipients × 20 donors.

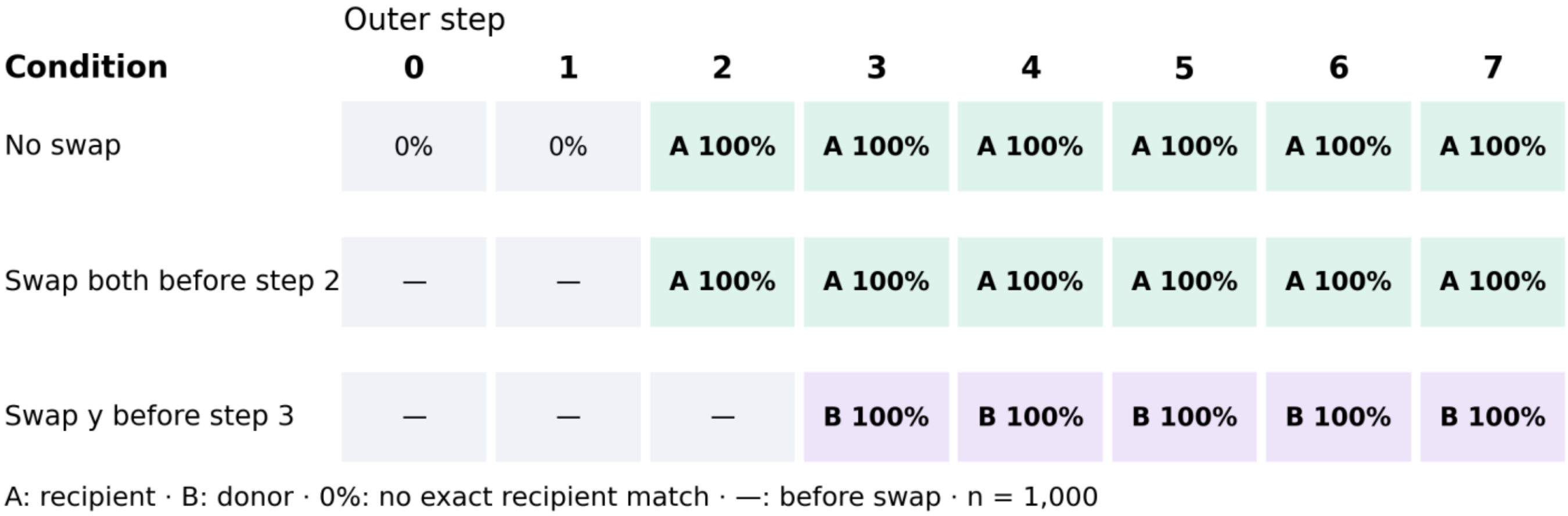

| | Outer step | | | | | | | |
| --- | --- | --- | --- | --- | --- | --- | --- | --- |
| **Condition** | **0** | **1** | **2** | **3** | **4** | **5** | **6** | **7** |
| No swap | 0% | 0% | **A 100%** | **A 100%** | **A 100%** | **A 100%** | **A 100%** | **A 100%** |
| Swap both before step 2 | — | — | **A 100%** | **A 100%** | **A 100%** | **A 100%** | **A 100%** | **A 100%** |
| Swap y before step 3 | — | — | — | **B 100%** | **B 100%** | **B 100%** | **B 100%** | **B 100%** |

A: recipient · B: donor · 0%: no exact recipient match · —: before swap · n = 1,000

The intervention distinguishes two roles for the carried state. Before the answer appeared, it affected timing but was interchangeable across tested instances without changing the answer at step 2. After the answer appeared, the prediction state controlled which answer was returned. This is evidence against instance-specific, hop-by-hop composition across outer steps in this run. It does not identify the algorithm executed inside step 2.

The split at the post-emergence boundary holds for all three seeds. Swapping `z` alone before step 3 kept the recipient’s answer on 99.6–100% of swaps, and swapping `y` alone gave the donor’s answer on 99.2–100%. Before the answer appeared, the seeds part ways. Seed 43 is less clean than seed 44: after both states were swapped before step 2, 29.5% of swaps (95% CI 28.6–30.4) matched the donor exactly at that step and none matched the hybrid. Seed 42 cannot be tested at that boundary at all, because its answer is already correct at step 0. Late answer retention therefore replicates across all three fits, while the clean pre-emergence result holds only for seed 44.

**Table 2. State swaps immediately before outer step 3.** Exact-instance accuracy at step 3 on the held-out test set, 1,000 recipients × 20 donors per seed; 95% bootstrap intervals over recipients.

| Seed | Swap `z` only: match recipient | Swap `y` only: match donor |
| --- | --- | --- |
| 42 | 100.0% [100.0, 100.0] | 100.0% [100.0, 100.0] |
| 43 | 99.6% [99.1, 99.9] | 99.2% [99.0, 99.4] |
| 44 | 100.0% [100.0, 100.0] | 100.0% [100.0, 100.0] |

**Figure 2. When the four-hop answer emerges across seeds.** Per-position validation accuracy for each separately trained TRM, by outer step. The 6.25% line marks chance. On the validation set, the first step at or above 99.9% is 0, 1, or 2 depending on the seed. This plot describes timing; the swaps in Figure 1 and Table 2 test state use. Seed 43 reaches 99.88% at step 1 on the held-out test set, just below the criterion, so Table 1 lists its emergence step as 2.

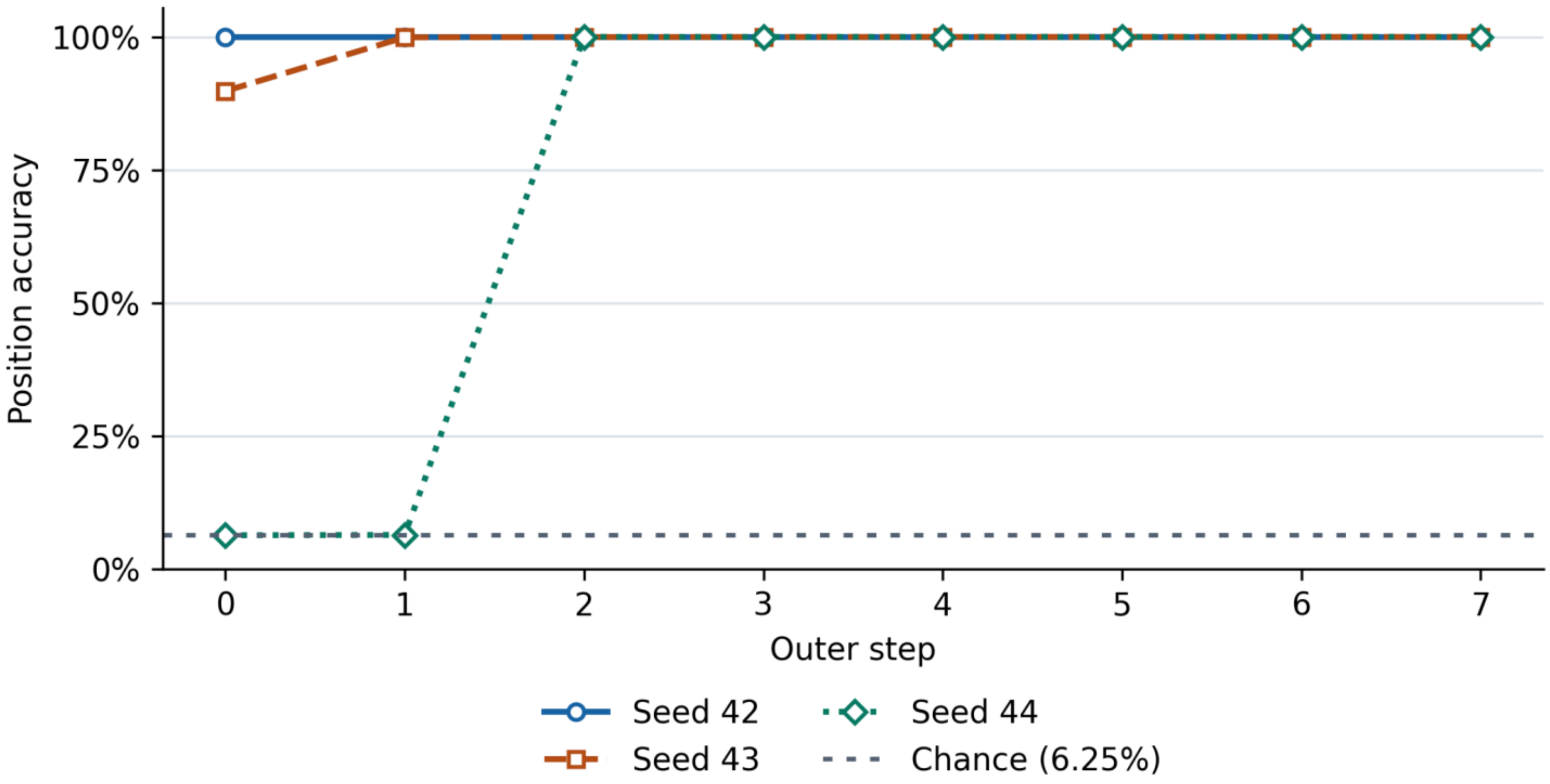

## 3.3 How often each pattern appears

Table 3 lists every fit that learned the full-visibility task and has a swap test. Two patterns need separating. After the answer appears, the result is uniform: in all five fits, swapping `z` left the recipient’s answer and swapping `y` produced the donor’s (5 of 5; Wilson 95% CI 57–100%). Before the answer appears, it is not. The readiness-only pattern of seed 44, where both states can be exchanged without changing whose answer comes out, shows up cleanly in one fit. Seed 43 fits neither pattern cleanly: swapping both states before step 2 removed the recipient's answer (0.0%) but produced the donor's on only 29.5%. The two pre-normalization fits show the opposite of seed 44, and seed 42 answers at step 0, which leaves no earlier boundary to test. With this few fits per family we report these as counts rather than rates, and we do not attribute the difference to normalization, gradient flow, or seed.

**Table 3. Swap outcomes across fits.** Exact-instance match at the step after the swap; held-out test set, 1,000 recipients × 20 donors; 95% bootstrap intervals.

| Fit | Emergence step | Swap `y` before 2: donor | Swap `y` and `z` before 2: recipient | Swap `z` before 3: recipient | Swap `y` before 3: donor |
| --- | --- | --- | --- | --- | --- |
| pc-r018, post-norm, detach, seed 42 | 0 | 100.0% [100.0, 100.0] | 0.0% | 100.0% | 100.0% |
| pc-r019, post-norm, detach, seed 43 | 2 | 0.7% [0.5, 0.9] | 0.0% | 99.6% [99.1, 99.9] | 99.2% [99.0, 99.4] |
| pc-r020, post-norm, detach, seed 44 | 2 | 0.0% | 100.0% [99.9, 100.0] | 100.0% | 100.0% |
| pc-r014, pre-norm, full BPTT, seed 42 | 2 | 98.8% [98.6, 99.0] | 0.0% | 99.9% [99.7, 100.0] | 99.9% [99.9, 99.9] |
| pc-r022, pre-norm, delayed `y`/halt loss | 2 | 96.9% [96.7, 97.2] | 0.0% | 100.0% | 100.0% |

**Figure 3. Swap outcomes across all five fits.** Exact-instance match rates for each swap condition in Table 3, on the held-out test set with 1,000 recipients × 20 donors per fit.

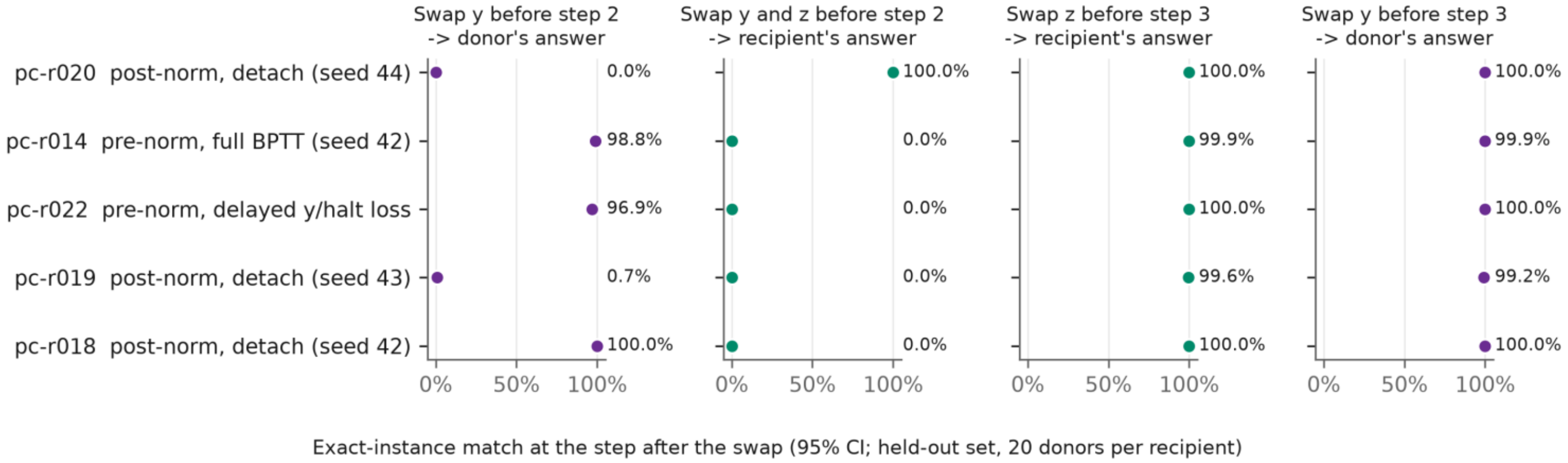

## 3.4 Auxiliary targets help learning without establishing state use at inference

With no auxiliary targets (pc-r017), final four-hop position accuracy was 6.280%. Adding only a one-hop target (pc-r021) yielded 6.306%. Supervising one-, two-, and three-hop targets (pc-r018) yielded 100%. Each corresponding single-pass comparator reached 100%. This single-seed comparison shows that the additional targets helped this TRM configuration learn within the 25-epoch budget. It does not establish that the targets are necessary in general or that the trained model uses those intermediate results across outer steps. The state swaps address the latter separately.

**Figure 4. Validation accuracy with different auxiliary targets.** Seed 42, four-hop task. Points show the actual evaluation epochs (10, 20, and 25); lines connect measurements and do not establish the exact epoch when learning occurred. Chance is 6.25%. The no-target and one-hop series nearly overlap.

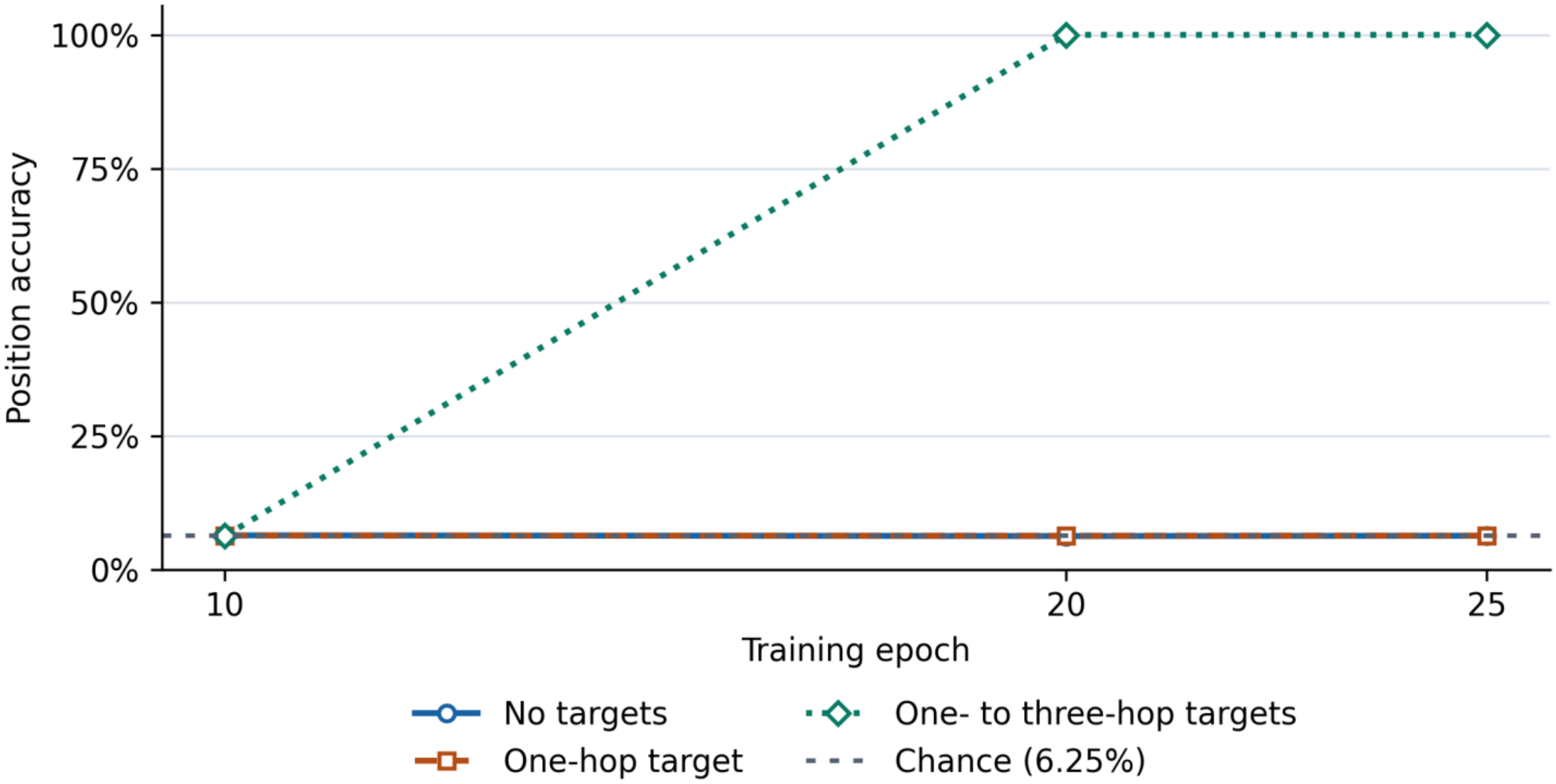

## 3.5 A reduced inner-update budget did not delay the answer in the earlier configuration

In the earlier pre-normalization sweep (pc-r008–011), all four settings of the inner-update budget reached 100% four-hop position accuracy at outer step 0 and at the final outer step. This is evidence that the earlier configuration could solve the full-visibility task without carrying instance-specific results across outer steps at inference. It is not evidence that a single transformer application sufficed: even the one-inner-update setting also applies the network to update `y`. The sweep is a separate single-seed check, not a replication of the post-normalization state-swap result.

The four-update sweep fit, pc-r009, and its Apple MPS replication, pc-r014, used the same nominal configuration and seed but different execution stacks (CUDA notebook versus MPS package). Both reached near-perfect final four-hop accuracy, but the first step at or above 99.9% was step 0 in pc-r009 and step 2 in pc-r014. Table 4 uses pc-r014. This difference shows that the emergence step was not fixed by the configuration and seed alone; it does not isolate which aspect of the training trajectory or execution stack accounts for the difference.

## 3.6 Delaying prediction and halt supervision did not eliminate early answers

Both pre-normalization fits first passed 99.9% four-hop position accuracy at outer step 2. The delayed-supervision run completed 25 epochs, with final four-hop position accuracy of 100.00% at the training log’s precision. On the 1,000 held-out recipients, the unperturbed delayed-supervision fit matched the recipient exactly on 99.1% of test instances at step 2 and on all of them at step 3. The prediction state was therefore useful before a correct complete answer was readable from the unperturbed output.

In the epoch-by-epoch pc-r022 log, four-hop position accuracy at step 3 was already displayed as 1.00 at epoch 3, while the unsupervised step-2 readout stayed between 0.47 and 0.60 through epochs 3–14 then rose to 0.9967 at epoch 20 and first met the 99.9% emergence criterion at epoch 22 (0.9992). Thus near-perfect correctness moved one outer step earlier during training even without a direct prediction loss at that step.

In both fits, swapping `y` before step 2 pulled the step-2 prediction toward B: 98.8% of swaps in pc-r014 (95% CI 98.6–99.0) and 96.9% in pc-r022 (96.7–97.2). Swapping `z` alone kept A on 99.9% and 99.1%, matching each fit’s unperturbed step-2 accuracy. Swapping both states gave the same step-2 totals as swapping `y` alone. In pc-r022, every output matched B one step later after either swap that involved `y`. No step-2 intervention in either fit exactly matched the hybrid. Under the `y`-only swap, positional agreement with the hybrid was 6.1% in both fits, the same as the chance overlap between donor and hybrid targets (6.1%).

**Table 4. State dependence at the first accurate outer step.** Exact-instance accuracy at step 2 on the held-out test set, 1,000 recipients × 20 donors; 95% intervals. The recipient and donor labels identify the target being scored. No hybrid matched exactly after any swap.

| Fit | Unperturbed: match A | Swap `z`: match A | Swap `y`: match B | Swap both: match A | Swap both: match B |
| --- | --- | --- | --- | --- | --- |
| pc-r020, post-normalization and detached training | 100.0% | 100.0% [99.9, 100.0] | 0.0% | 100.0% [99.9, 100.0] | 0.0% |
| pc-r014, pre-normalization and full backpropagation | 99.9% [99.6, 100.0] | 99.9% [99.7, 100.0] | 98.8% [98.6, 99.0] | 0.0% | 98.8% [98.7, 99.0] |
| pc-r022, same family with delayed prediction and halt supervision | 99.1% [98.5, 99.6] | 99.1% [98.5, 99.6] | 96.9% [96.7, 97.2] | 0.0% | 96.9% [96.7, 97.2] |

**Figure 5. The same answer timing can hide different state dependence.** Exact recipient and donor matches at step 2 after both carried states were swapped before that step. Each fit uses 1,000 held-out recipients with 20 donors each; whiskers are 95% bootstrap intervals, mostly narrower than the line width.

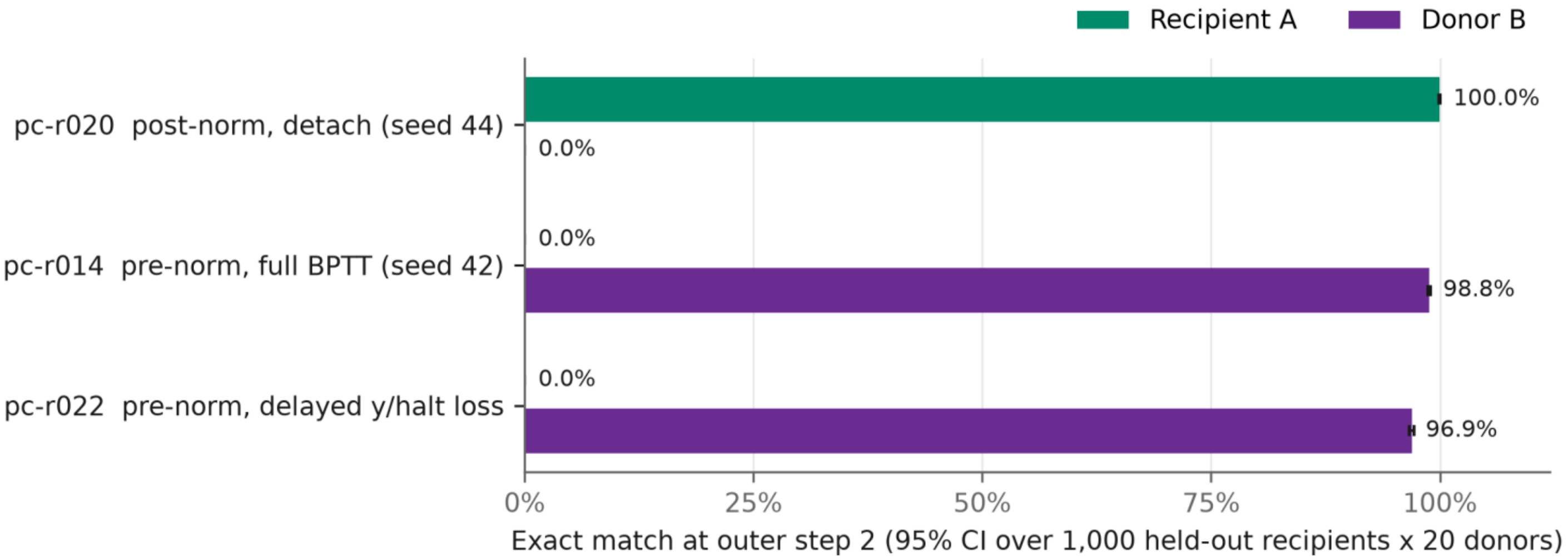

## 3.7 The same signature in a public Sudoku-Extreme TRM

Unlike pointer chasing, Sudoku-Extreme is solved gradually. The unperturbed public checkpoint solved 24.9% of the 1,000 test puzzles exactly at outer step 0 and 86.9% (95% CI 84.8–88.9) at step 15, close to the 86% reported for it [7]. Resetting both states before step 4 set the recipient back to the step-0 level, after which it climbed again and finished at 84.9%. How far along a solution is therefore lives in the carried state, not in the step count.

The two carried states again did different jobs. Exchanging `z` before step 4 left the final solve rate at 87.4% (85.6–89.2), within a point of the unperturbed run. Exchanging `y` did not: no recipient puzzle was solved exactly at any later step (0.0%), and the output stayed on the donor’s solution, which it matched on 79.3% (78.3–80.3) of the recipient’s blank cells at the last step, against a chance agreement of 11.1%. An earlier swap, before step 1, gave a weaker pull toward the donor (48.7% of blank cells), a swap before step 12 a stronger one (89.0%), and none of the five swap points recovered a single recipient puzzle. Over the remaining steps the model kept refining the solution held in `y` and did not return to the one its own input specified.

**Figure 6. State swaps in a public TRM on Sudoku-Extreme.** Left: share of recipient puzzles solved exactly at each outer step without intervention, after resetting both states, and after swapping in a donor’s `z` or `y`, all before step 4; the `z`-swap curve lies almost on top of the unperturbed one. Right: agreement with the donor’s solution on the recipient’s blank cells after a `y` swap at each tested step; the dashed line marks the agreement of two unrelated solutions. 1,000 test puzzles, 5 donors each.

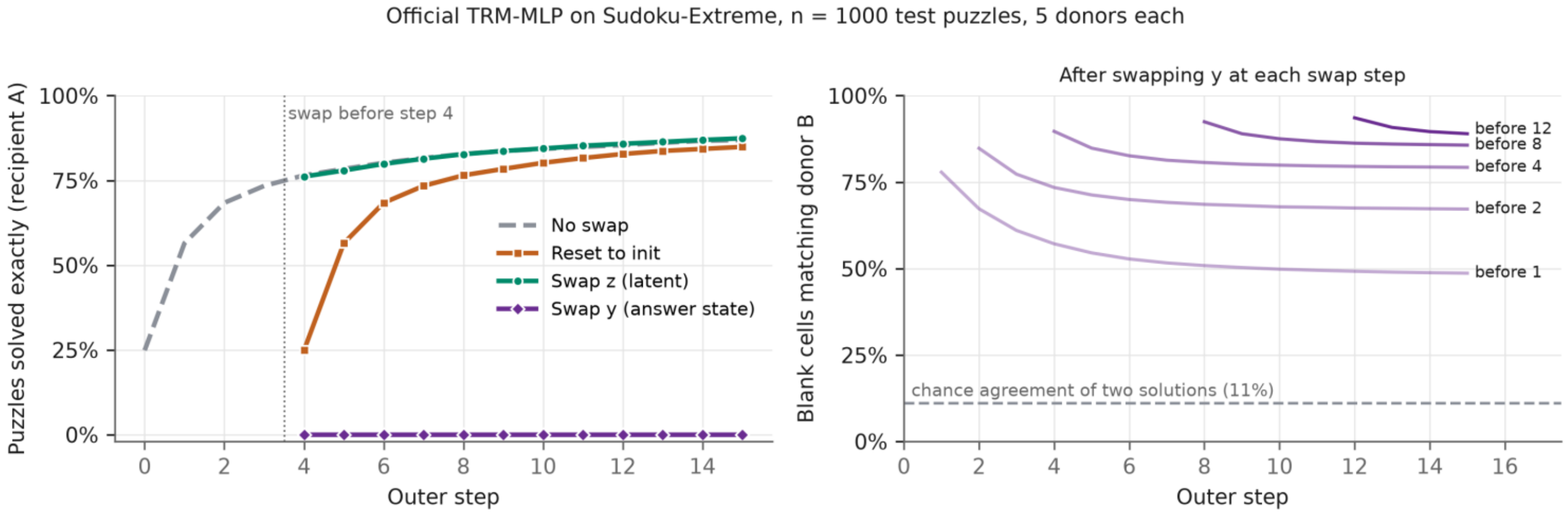

# 4 Discussion

In the seed-44 post-normalization fit, the entering states could be exchanged without changing the step-2 answer; reinitializing them delayed that answer. In the two pre-normalization fits, exchanging the entering prediction state changed whose answer was produced, even though their unperturbed readouts were also at chance before step 2. Together, these experiments show why answer timing alone is a poor proxy for what the model carries. The pre-normalization result supports causal use of answer-related information in `y`, not continuation of the particular donor-prefix/recipient-suffix computation we tested.

The scope is limited: one full-visibility four-hop task with five learned fits, a single public checkpoint on a second task, and a finite set of interventions. Evaluation at shorter hop depths is downward transfer only. In seed 43, final two-hop accuracy was 93.66% even though four-hop accuracy was 99.98%; the four-hop result does not imply uniform transfer across depths. In pc-r022, some unsupervised steps at K=2 and K=3 logged 0.000 position accuracy, not chance; we do not interpret those readouts. The pre-emergence swap does not rule out instance-specific information being encoded in earlier states, and it does not identify what happens within the inner updates. In separate cumulative-revelation runs, the TRM remained near chance even once all maps were visible, including when final-answer supervision was delayed until the answer was knowable. The comparator continued to see all maps from the outset, so those runs do not test a matched information schedule.

Our main claim is an existence claim. Two fits whose answers appear at the same outer step can depend on their carried state in different ways, and a swap scored against recipient, donor, and hybrid answers detects the difference. We do not claim that normalization, gradient flow, or the training objective causes it. The two families differ in all of these, and the cleanest post-normalization case also differs in seed, so any attribution would need models that change one factor at a time with several seeds each, which we leave to future work. In pc-r022, early final-answer and halt losses were not needed for near-perfect step-2 prediction or for dependence on the donor’s state, but two loss terms changed at once, and the change in validation cadence can reorder later training batches when the loaders share a random-number generator. Salvatori et al. [3, Table 6] found that truncated gradients cost more in a factor graph, where information has to cross more message-passing rounds, than in a peer graph;

isolating gradient horizon is a natural next step. Sesodia et al. [6] report positive state use on a different task with a different training schedule. The post-emergence result is the one that travels: in every pointer-chase fit and in the public Sudoku model, `y` carried the answer forward and `z` could be exchanged without changing it.

# 5 Conclusion

The first step at which a recurrent model answers correctly is not enough to determine what the preceding steps contributed. In one fit, an exchange of all carried states left the answer unchanged. In two others, the same exchange changed whose answer the model gave, even in a fit trained without prediction or halt supervision before its first accurate step. Once an answer existed, every model we examined kept it in the prediction state, including a TRM trained by other authors on Sudoku-Extreme. Scoring each swap against the recipient, donor, and hybrid answers is a direct way to tell these kinds of state dependence apart.

# References

1. Jolicoeur-Martineau, A. (2025). Less is more: Recursive reasoning with tiny networks. arXiv.

2. Sanford, C., Hsu, D., and Telgarsky, M. (2024). Transformers, parallel computation, and logarithmic depth. ICML.

3. Salvatori, T., Forasassi, M., Toumi, A., and de Felice, G. (2026). Tiny Recursive Message Passing. arXiv:2610.18649v2, revised November 26, 2026.

4. Elazar, Y., Ravfogel, S., Jacovi, A., and Goldberg, Y. (2021). Amnesic probing: Behavioral explanation with amnesic counterfactuals. TACL.

5. Geiger, A., Ibeling, D., Zur, A., Chaudhary, M., Chauhan, S., Huang, J., Arora, A., Wu, Z., Goodman, N., Potts, C., and Icard, T. (2025). Causal Abstraction: A Theoretical Foundation for Mechanistic Interpretability. *Journal of Machine Learning Research*, 26(83), 1–64.

6. Sesodia, M., Sock, J., Torr, P., and Schroeder de Witt, C. (2026). Inside the loop: A mechanistic study of looped transformers on permutation traversal. arXiv.

7. Illouz, M. (2026). Resample the Answer: Where to Spend Test-Time Compute in Recursive Reasoning. arXiv:2610.16427. Checkpoint: huggingface.co/MaximeILL/GAR_ckpts.